\documentclass[11pt]{article}
\usepackage[preprint]{acl}

\usepackage{times}
\usepackage{latexsym}
\usepackage[T1]{fontenc}
\usepackage[utf8]{inputenc}
\usepackage{microtype}
\usepackage{inconsolata}
\usepackage{graphicx}

\usepackage{amsmath,amssymb}
\usepackage{booktabs}
\usepackage{enumitem}
\AtBeginDocument{\setlength{\parfillskip}{0pt plus 0.75\columnwidth}}
\usepackage{multirow}
\usepackage{xspace}
\usepackage{xcolor}
\usepackage{colortbl}
\usepackage{tikz}
\usetikzlibrary{arrows.meta,positioning,fit,shapes.geometric}

\usepackage[scaled=0.92]{montserrat}   
\usepackage[most]{tcolorbox}
\usepackage{environ}
\usepackage{fontawesome5}              
\definecolor{cardbg}{RGB}{236,242,255}      
\definecolor{cardframe}{RGB}{199,215,254}
\definecolor{cardbrand}{RGB}{37,84,214}    
\definecolor{cardink}{RGB}{17,24,39}
\definecolor{cardlink}{RGB}{37,84,214}
\definecolor{afa}{RGB}{37,84,214}   
\definecolor{afb}{RGB}{217,119,6}
\newcommand{\af}[1]{\textsuperscript{\normalfont\sffamily\bfseries\scriptsize #1}}
\newcommand{\cardauthor}[2]{\mbox{#1\af{#2}}}
\newcommand{\cardauthors}{%
  \cardauthor{Wenrui Bao}{\textcolor{afa}{1}},\quad
  \cardauthor{Anh Dao}{\textcolor{afa}{1}},\quad
  \cardauthor{Chetan Choudhary}{\textcolor{afa}{1}},\quad
  \cardauthor{Huanrui Yang}{\textcolor{afb}{2}},\quad
  \cardauthor{Di Wu}{\textcolor{afa}{1}},\quad
  \cardauthor{Yuzhang Shang}{\textcolor{afa}{1}}}
\newcommand{\cardaffils}{%
  \af{\textcolor{afa}{1}}University of Central Florida,\quad
  \af{\textcolor{afb}{2}}University of Arizona}
\newcommand{\cardrow}[3]{\makebox[1.1em][c]{\textcolor{cardlink}{#1}} & \textbf{#2} & \textcolor{cardlink}{\texttt{#3}}}
\newcommand{\cardlinks}{
  \renewcommand{\arraystretch}{1.25}%
  \begin{tabular}[b]{@{}c@{\hspace{7pt}}l@{\hspace{14pt}}l@{}}
  \cardrow{\faGlobe}{Project page}{\href{https://bwr-hhh.github.io/AtomHarness/}{https://bwr-hhh.github.io/AtomHarness}} \\
  \cardrow{\faGithub}{Repository}{\href{https://github.com/BWR-hhh/AtomHarness}{https://github.com/BWR-hhh/AtomHarness}} \\
  \cardrow{\faEnvelope}{Contact}{wenrui.bao@ucf.edu}
  \end{tabular}}
\newcommand{\cardfootright}{\textbf{Preprint}\ \textperiodcentered\ December 2026}

\newcommand{\sys}{\textbf{\textsc{AtomHarness}}\xspace}
\newcommand{\pio}{$\pi_{0.5}$\xspace}
\newcommand{\lp}{LIBERO-PRO\xspace}
\newcommand{\rt}{RoboTwin~2.0\xspace}
\newcommand{\hvla}{Harness~VLA\xspace}

\usetikzlibrary{tikzmark}
\definecolor{oursrow}{HTML}{DCE8FF}
\newcounter{hlrow}
\newcommand{\hlbegin}{\stepcounter{hlrow}\tikzmark{hlA\thehlrow}%
  \tikz[remember picture,overlay]{\fill[oursrow,rounded corners=4.5pt]
    ([xshift=-\tabcolsep,yshift=-4.6pt]pic cs:hlA\thehlrow) rectangle ([yshift=10.0pt]pic cs:hlB\thehlrow);}}
\newcommand{\hlend}{\tikzmark{hlB\thehlrow}}
\newcommand{\hlbeginslim}{\stepcounter{hlrow}\tikzmark{hlA\thehlrow}%
  \tikz[remember picture,overlay]{\fill[oursrow,rounded corners=3.8pt]
    ([xshift=-\tabcolsep,yshift=-3.3pt]pic cs:hlA\thehlrow) rectangle ([yshift=8.6pt]pic cs:hlB\thehlrow);}}

\begin{document}
\RenewEnviron{abstract}{\global\let\abstracttext\BODY}
\begin{abstract}
Robot-use agents (RUAs) have rapidly gained traction in robot manipulation.
An RUA is an LLM agent that perceives the scene through tools and controls the arm with analytic primitives, often with a frozen vision-language-action model (VLA) as one more primitive.
RUAs are robust where end-to-end policies are not.
However, this robustness usually comes from calling the LLM at every step, which makes them expensive and slow.
We ask whether the LLM is actually needed at every step.
To answer this, we split a task into \emph{atomic actions} (atoms), short motions with one checkable effect.
We find that executing an atom requires precise control rather than reasoning, and that analytic primitives and the VLA have different strengths across atom types.
Based on this finding, we propose \sys, an RUA harness organized around atoms instead of per-step LLM calls.
An LLM planner translates the instruction into a task-level plan, each atom is executed by an analytic primitive or the frozen VLA according to their strengths, and an LLM agent is invoked only to recover from failures.
Without task memory or fine-tuning, \sys raises the success rate of a frozen \pio by 48.0 points on \lp and 15.8 points on \rt, and matches \hvla on \lp with one seventh of the LLM calls and about 80 times fewer input tokens.
\end{abstract}

\twocolumn[{%
\begin{tcolorbox}[enhanced,colback=cardbg,colframe=cardframe,arc=14pt,boxrule=0.6pt,
  left=22pt,right=22pt,top=20pt,bottom=16pt,width=\textwidth]
{\sffamily\bfseries\fontsize{20}{24}\selectfont\raggedright\color{cardink}
 \textcolor{cardbrand}{\sys}: Atomic-Level Harnessing\\ for Efficient Robot-Use Agents\par}
\vspace{10pt}
{\sffamily\bfseries\small\raggedright\cardauthors\par}
\vspace{8pt}
{\small\raggedright\cardaffils\par}
\vspace{12pt}
{\normalsize\setlength{\parindent}{0pt}\abstracttext\par}
\vspace{12pt}
{\sffamily\footnotesize\noindent\cardlinks\hfill\cardfootright\par}
\end{tcolorbox}
\vspace{8.75pt}
}]

\begin{figure*}[t!]
\centering
\includegraphics[width=\textwidth]{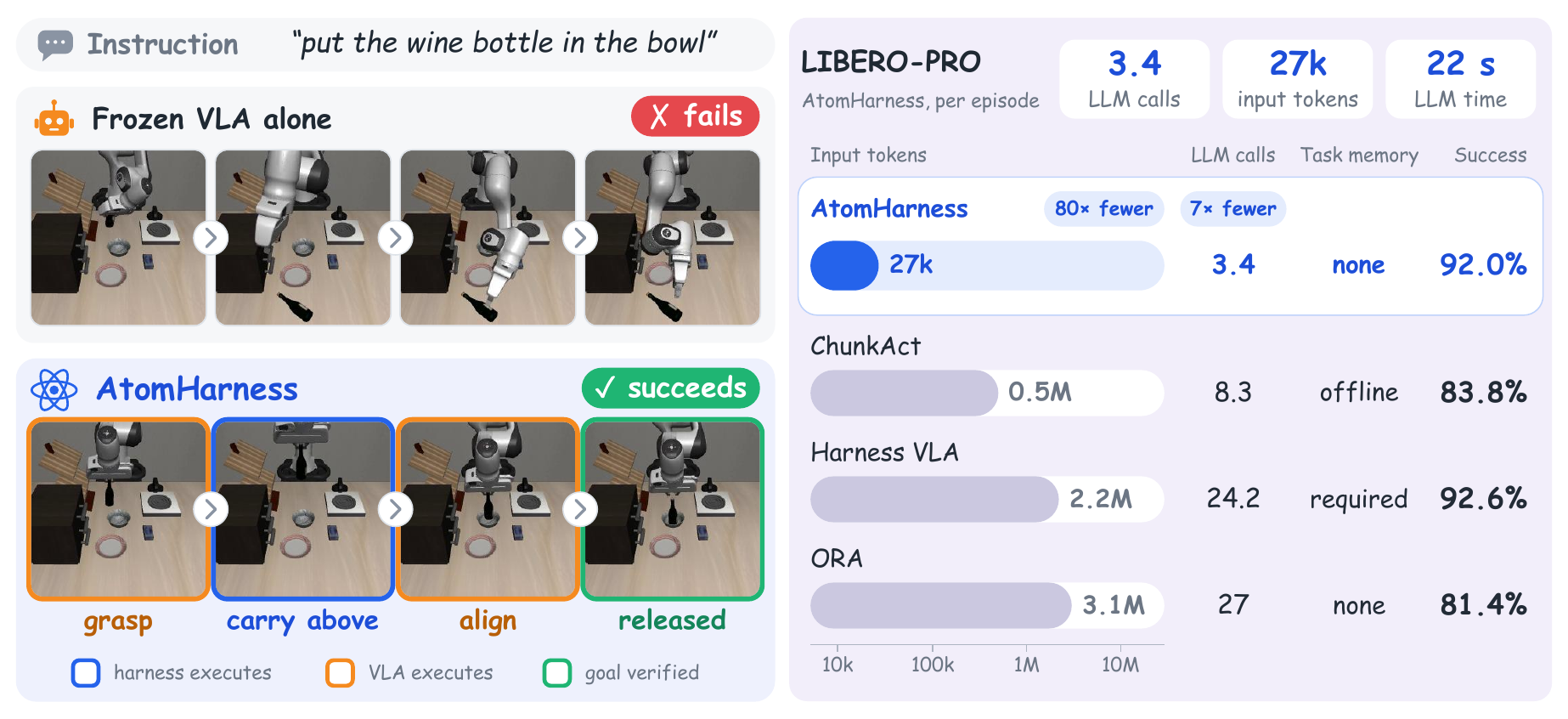}
\caption{\sys keeps the robustness of robot-use agents (RUAs) at a fraction of their LLM cost. Left: on a \lp episode that the frozen VLA alone fails, \sys succeeds by assigning each atom to the harness (blue) or to the VLA (orange) and verifying the goal (green). Right: on \lp, \sys reaches a success rate comparable to \hvla with 7$\times$ fewer LLM calls and 80$\times$ fewer input tokens.}
\label{fig:teaser}
\vspace{-10pt}
\end{figure*}
\section{Introduction}
\label{sec:intro}

Agentic robotics has rapidly gained traction in robot manipulation~\citep{zhang2026harness,lai2026agentic,yang2026ora,fu2026capx,si2026fewer,liu2026agenticroborl}.
Its central component is the robot-use agent (RUA)~\citep{isola2026robotuse}, an LLM agent that perceives the scene through tools and moves the arm with analytic primitives.
Some RUAs act through these primitives alone~\citep{yang2026ora,gao2026hexashell,li2026roboharnessrl}, while others also call a frozen vision-language-action model (VLA) as one more primitive~\citep{zhang2026harness,xu2026chunkact,bao2026recursive}.
In both cases, the agent makes manipulation robust where an end-to-end policy such as \pio~\citep{black2025pi05} is not, namely when a scene or a task departs from the training data~\citep{zhou2025liberopro,fei2025liberoplus,chen2026robotwin}.

However, this robustness usually comes from calling the LLM at every step, to choose the next primitive and its arguments.
These repeated calls make RUAs expensive and slow.
On the cost side, \hvla needs 24 LLM calls and 2.2M input tokens per episode~\citep{xu2026chunkact}, and a tool-calling agent on \lp~\citep{zhou2025liberopro} needs 21 calls and 1.2M tokens per solved episode~\citep{si2026fewer}.
On the time side, \hvla spends several minutes of planning per episode~\citep{zhang2026harness}.
In other systems, model requests alone take 42\,s per episode~\citep{liu2026guava}, and episodes with a VLM in the loop take 43 to 327\,s instead of 31 to 35\,s~\citep{lai2026agentic}.
\hvla also relies on a memory built from an earlier run of the same task.
The robustness is thus paid for with LLM cost and waiting time in every episode.

This raises a question: is the LLM actually needed at every step?
To find out, we split a manipulation task into finer units, which we call \emph{atomic actions}, or \emph{atoms}.
An atom is a short motion with one physical effect that can be checked when it ends, such as moving above an object, grasping it or pulling a drawer.
Once the goal of an atom is fixed, all that remains is to carry it out precisely, which is exactly what an LLM is not good at.
Executing an atom can therefore be handed directly to an analytic primitive or to the VLA.
The LLM is then used only to plan the task and to recover from failures, which is exactly where it brings the most benefit.
At the level of atoms, we also find that analytic primitives and the VLA have different strengths.
Primitives are precise in free-space atoms, whereas the VLA succeeds in contact atoms.
Atoms thus also let us draw on the strengths of each source of actions.

Based on this finding, we propose \sys, an RUA harness organized around atoms instead of per-step LLM calls.
Its design follows one principle: every decision is made by the cheapest component that can make it reliably.
Specifically, \sys first invokes an LLM planner that translates the instruction into a task-level plan, from which the chain of atoms is derived.
Each atom is then executed by an analytic primitive or by the frozen VLA, with different types of atoms assigned to the executors based on their different strengths (Figure~\ref{fig:teaser}).
However, when facing a failure, the robot encounters a situation that differs entirely from the planned one, where both the primitives and the VLA perform poorly.
\sys therefore still relies on an LLM agent to handle such cases.
Overall, \sys preserves the robustness of RUAs while eliminating per-step LLM calls.

We evaluate \sys on \lp with one arm and on domain-randomized \rt with two arms, using public \pio checkpoints that we never fine-tune.
It raises the success rate of the frozen VLA from 44.0\% to 92.0\% on \lp and from 46.8\% to 62.6\% on \rt.
On \lp it is level with \hvla (92.6\%) at a small fraction of its LLM cost and time (Figure~\ref{fig:teaser}).
We further conduct an ablation study, which confirms that each component of \sys contributes to its performance.
In summary, our contributions are:
\begin{itemize}[leftmargin=1.2em,labelsep=0.45em,topsep=4pt,itemsep=3pt,parsep=0pt,partopsep=0pt]
\item \textbf{Atom-level decomposition.} We decompose manipulation into atomic actions with checkable effects. This decomposition isolates where the LLM actually helps in an RUA and thus removes the unnecessary LLM calls. It also allows us to exploit the different strengths of analytic primitives and the VLA (\S\ref{sec:method}).
\item \textbf{A harness pipeline built on atoms.} We build \sys on this decomposition. A planner states the goal, a scripted harness and a frozen VLA execute the atoms with a check at every handover, and an LLM agent acts only after a failure. It needs no task memory, task-specific code or VLA fine-tuning (\S\ref{sec:method-handover}, \S\ref{sec:method-two}).
\item \textbf{Higher success at a fraction of the LLM cost and time.} \sys improves the same frozen \pio on both benchmarks. On \lp it matches the level reported for \hvla with one seventh of the LLM calls, about 80 times fewer input tokens and less than a quarter of its reported planner duration \mbox{(\S\ref{sec:results}, \S\ref{sec:analysis})}.
\end{itemize}

\section{Related Work}
\label{sec:related}

\paragraph{LLM planners over skills.}
Language models have long been used to sequence robot skills, by scoring skills~\citep{ichter2023say}, closing the loop with scene feedback~\citep{huang2023inner}, writing policy code~\citep{liang2023code} or composing value maps~\citep{huang2023voxposer}.
Task and motion planning~\citep{garrett2020pddlstream} supplies the symbolic counterpart, hierarchical VLAs pass language sub-goals to a low-level policy~\citep{belkhale2024rth,shi2025hi}, and \citet{dalal2025local} combine planned transport with learned local policies.
Atomic Policy~\citep{zhang2026atomic} lets a VLM state a task as predicates, orders them with a symbolic solver into atomic skills, and trains a policy for each skill on demonstrations segmented into phases.
In contrast, \sys trains nothing. It assigns each atom to the component that can already execute it: a geometric script, a frozen VLA or, after a failed check, the LLM agent.

\paragraph{Agentic harnesses around frozen VLAs.}
\hvla~\citep{zhang2026harness} introduced the setting we study: an LLM agent calls analytic primitives and a frozen VLA, guided by a memory built from an earlier run of the same task.
Follow-up work lowers the agent's cost by compiling that memory into chunks of primitives~\citep{xu2026chunkact}, gating VLA calls~\citep{xu2026drop} or training the planner~\citep{liu2026agenticroborl,liu2026generalizing}.
Other systems drop the VLA~\citep{yang2026ora,gao2026hexashell,li2026roboharnessrl}, let a judge or an agent step in only after an error of a policy that runs the whole task~\citep{li2026spotter,cui2026agent,cen2026reasoning}, or let the LLM write policy code for each task beforehand~\citep{lai2026agentic}.
In these systems the LLM chooses primitives and their arguments at many steps, the policy runs the whole task without a scripted executor, or the saving depends on per-task memory or preparation.
In contrast, \sys leaves the per-step decisions to geometry and calls the LLM only to state the goal and after a failed atom, with no task memory and no per-task code.

\begin{figure*}[t]
\centering
\includegraphics[width=\textwidth]{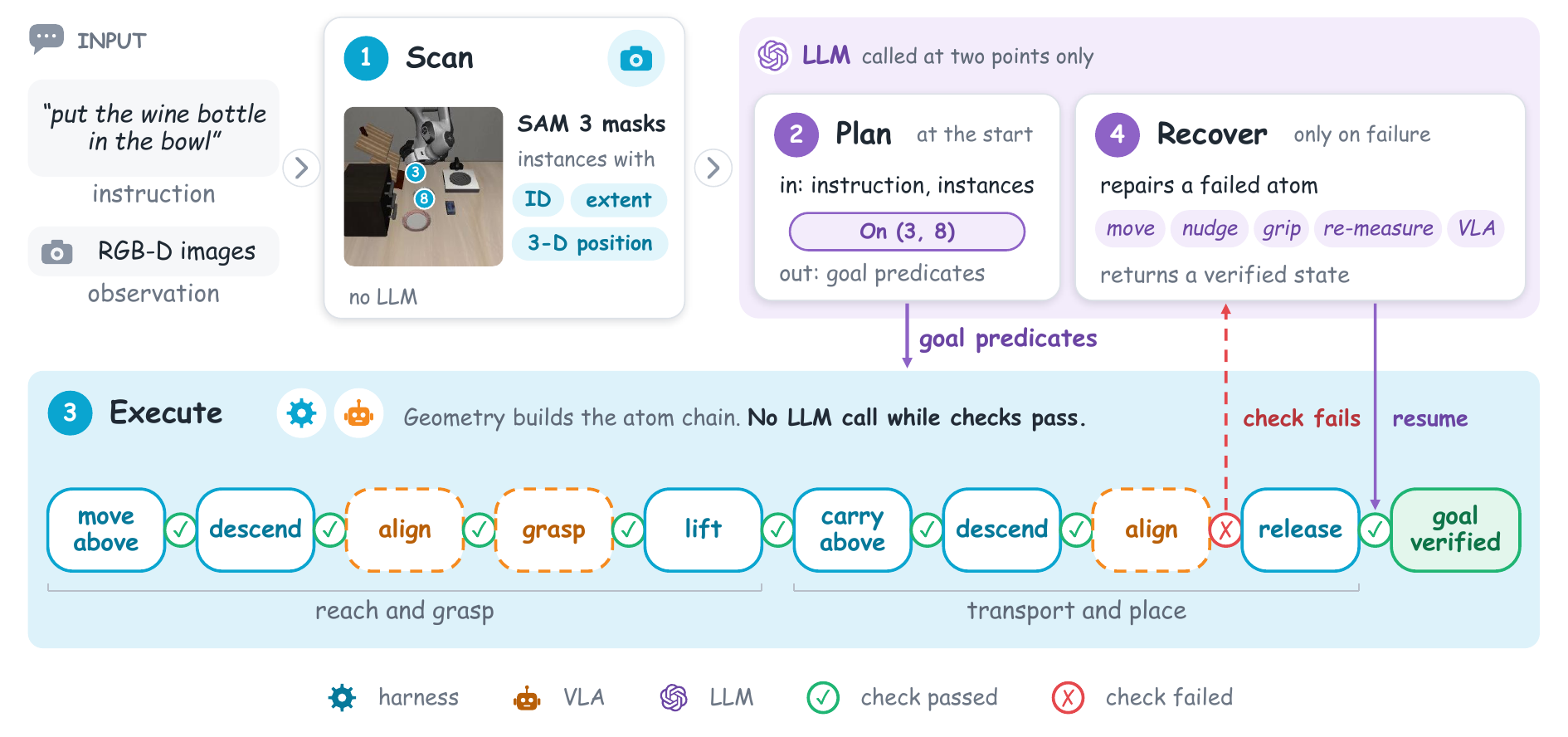}
\caption{Overview of \sys. Scan: perception turns the scene into instances with measured geometry, without an LLM call. Plan: an LLM states the goal as predicates over these instances. Execute: geometry builds a chain of atoms, each run by the scripted harness or the frozen VLA and checked when it ends. Recover: only when a check fails does an LLM agent repair the atom and return a verified state. The LLM is thus called at two points only.}
\label{fig:overview}
\vspace{-0.2in}
\end{figure*}
\paragraph{Handover and robustness of VLAs.}
A policy degrades when it starts from the end state of another skill~\citep{zhang2026exploring,wang2026causeway}. Remedies move the arm or repair the scene with scripted motions before the VLA acts~\citep{agrawal2026skipvla,zhang2026vlas}, or add a learned corrector, which was not found better than a scripted retreat~\citep{sheng2026learned}.
We observe this effect with a frozen \pio inside \sys (\S\ref{sec:analysis}). The handover is designed around it: the VLA receives single atoms only where the checkpoint follows atom prompts and whole tasks otherwise, and every handover passes an effect check.

\section{Method}
\label{sec:method}

\sys splits a manipulation task into atomic actions, or \emph{atoms}. An atom is a short motion with one physical effect that can be checked when it ends. Every atom goes to one of three executors: a scripted geometric controller (the \emph{harness}), a frozen VLA, or, after a failure, an LLM agent.
An episode has four stages (Figure~\ref{fig:overview}): scan, plan, execute, recover.
This section describes the design independently of a benchmark. Its implementations on a single-arm and a bimanual benchmark are given in \S\ref{sec:method-two}.

\subsection{Scan: instances with measured geometry}
At the start of an episode the robot looks at the scene with its fixed camera and its wrist cameras.
Class-agnostic proposals from the depth image are turned into masks by SAM~3~\citep{carion2026sam} with point prompts, and each mask becomes an \emph{instance} with an integer ID and a measured 3-D position and extent.
No object name is needed to create an instance, and no simulator state is read: the harness sees RGB-D images, camera models and the robot's joint state.

\subsection{Plan: goal predicates only}
The planner LLM receives the task instruction, an image annotated with the instance IDs, one crop per instance and a table of the measured instances.
It answers with a list of goal predicates over instance IDs and names the instances involved.
The vocabulary is small (Appendix~\ref{sec:app-vocab}) and is the same for all tasks of a benchmark.
The reply is validated against a schema that has no field for coordinates, poses, motions or code, so the planner plans the task and does not plan the motions inside the atoms.
It may suggest an order among the goals. Prerequisites (opening a drawer before putting something into it) and the final order are set by the harness.
The planner is called at the start of the episode, with at most one repair of a malformed reply.
A goal that the vocabulary cannot express is marked as such, and the task is routed to the VLA (\S\ref{sec:method-two}).

\subsection{Execute: atoms and their owners}
Each goal predicate is expanded by fixed rules into an ordered chain of atoms.
A transport goal, for example, becomes: move above the object, descend, align, grasp, lift, carry above the target, descend, align, release, retreat.
Where the gripper goes, which arm moves, which grasp is used and in what order the goals are served are computed from the measured geometry, not by a model.

Every atom kind has an \emph{owner}.
Atoms in free space or with a simple contact condition (move, carry, descend, lift, release) belong to the harness, which executes them with a closed-loop controller or a motion planner.
Atoms whose success depends on contact details (the final alignment before a grasp, the grasp itself, pulling a drawer, pushing a door, turning a knob) can be given to the VLA. It is prompted with a short instruction for that atom and stopped by a rule on the measured effect.
The LLM agent owns no atom kind in advance. It becomes the owner only after an atom has failed and the scripted and VLA options are exhausted (\S\ref{sec:method-recover}).

\subsection{Handover: checks at atom boundaries}
\label{sec:method-handover}
Because consecutive atoms can have different owners, every atom ends with a check of its effect, and the next atom starts only from a state that passed it.
Checks use the robot's own measurements (Appendix~\ref{sec:app-atoms}).
After a motion, the end-effector must lie inside a tolerance box around the atom's target.
After a grasp, the finger width must indicate an object of the expected size, and after a lift the object must have risen with the hand.
Goal-level effects, such as an open drawer or an object on its target, are measured again by perception.
A harness atom that fails its check stops the chain rather than passing an unverified state on.
A VLA atom that fails is retried once and then replaced by a scripted version where one exists.
After the last atom of a goal, the goal predicate itself is verified by perception.

\begin{table*}[t]
\centering
\small
\newcommand{\dl}[1]{{\footnotesize\textcolor{black!55}{#1}}}
\newcommand{\na}{\textcolor{black!45}{--}}
\setlength{\tabcolsep}{3.0pt}
\begin{tabular}{l cccccccc c@{}l@{}}
\toprule
\textbf{Method} & Spat-T & Spat-S & Obj-T & Obj-S & Goal-T & Goal-S & L10-T & L10-S & \textbf{Overall} \\
\midrule
OpenVLA~\citep{kim2024openvla}       & 0.0 & 0.0 & 0.0 & 0.0 & 0.0 & 0.0 & 0.0 & 0.0 & 0.0 \\
$\pi_0$~\citep{black2025pi0}         & 0.0 & 0.0 & 0.0 & 2.0 & 0.0 & 0.0 & 0.0 & 0.0 & 0.3 \\
\pio~\citep{black2025pi05}           & 1.0 & 20.0 & 1.0 & 17.0 & 2.0 & 38.0 & 1.0 & 8.0 & 11.0 \\
MolmoAct~\citep{lee2025molmoact}     & 0.0 & 0.0 & 0.0 & 6.0 & 0.0 & 0.0 & 6.0 & 0.0 & 1.5 \\
NORA~\citep{hung2025nora}            & 0.0 & 0.0 & 0.0 & 0.0 & 0.0 & 0.0 & 0.0 & 0.0 & 0.0 \\
X-VLA~\citep{zheng2026xvla}          & 0.0 & 0.0 & 8.0 & 2.0 & 9.0 & 1.0 & 10.0 & 0.0 & 3.8 \\
AtomVLA~\citep{sun2026atomvla}       & 1.0 & 16.0 & 0.0 & 10.0 & 11.0 & 2.0 & 9.0 & 1.0 & 6.3 \\
\pio, RLinf checkpoint~\citep{zhang2026harness} & 42.0 & 59.0 & 71.0 & 78.0 & 45.0 & 42.0 & 49.0 & 14.0 & 50.0 \\
\midrule
CaP-X~\citep{fu2026capx}             & 14.0 & 12.0 & 18.0 & 22.0 & 17.0 & 26.0 & \na & \na & 18.2 \\
RATS~\citep{zhang2026playful}        & 31.0 & 29.0 & 63.0 & 61.0 & 36.0 & 43.0 & \na & \na & 43.8 \\
\hvla, GPT-6 Astra~\citep{zhang2026harness} & \textbf{100.0} & \textbf{98.0} & \textbf{100.0} & \textbf{99.0} & 88.0 & \textbf{99.0} & \textbf{85.0} & 72.0 & \textbf{92.6} \\
\midrule
\hlbegin\rule[-4.2pt]{0pt}{13.8pt}\sys                           & 97.0 & \textbf{98.0} & \textbf{100.0} & \textbf{99.0} & \textbf{99.0} & 86.0 & 79.0 & \textbf{78.0} & 92.0 & \hlend \\
\bottomrule
\end{tabular}
\caption{Results on \lp (success rate in \%, 100 episodes per column). \sys and \hvla use the same frozen RLinf checkpoint of \pio. A dash marks cells that were not reported; the overall value of those rows covers six cells. Bold marks the best value per column.}
\label{tab:main}
\vspace{-0.21in}
\end{table*}

\subsection{Recover: an agent at failure points}
\label{sec:method-recover}
When the options for an atom are exhausted, an LLM agent takes over that goal.
It sees the instruction, the goal, the history of the failed atom and current images. It acts through a small set of tools that wrap the harness's own motions (move, nudge, turn, open and close the gripper, lift, re-measure an object) and one call to the VLA (Appendix~\ref{sec:app-agent}).
The agent returns control by declaring the goal done, which the harness verifies, by asking for the chain to be run again from the state it left, or by giving up.
It is not called while atoms succeed, so most episodes run without it (\S\ref{sec:analysis}).

\section{Experimental Setup}
\label{sec:setup}

\paragraph{Benchmarks.}
\textbf{\lp}~\citep{zhou2025liberopro} perturbs LIBERO~\citep{liu2023libero} tasks.
Following \citet{zhang2026harness}, we use its task perturbation (T, a new target object or action) and its position perturbation (S, new object positions) on the four suites (Spatial, Object, Goal, Long). This gives 8 cells of 10 tasks each.
\textbf{\rt}~\citep{chen2026robotwin} has 50 bimanual tasks, and we evaluate in its domain-randomized setting.

\paragraph{Models.}
The VLA is a public \pio~\citep{black2025pi05} checkpoint that we never fine-tune:
the LIBERO checkpoint released with RLinf~\citep{yu2026rlinf} on \lp, and the official \rt \pio checkpoint~\citep{chen2026robotwin}, which to our knowledge was trained on clean scenes only.
Perception uses SAM~3~\citep{carion2026sam} on RGB-D camera images.
The planner and the agent are the same LLM, GPT-6 Astra~\citep{openai2026gpt6astra} on \lp and \rt, at low reasoning effort.
The implementation builds on the open-source code base of \citet{zhang2026harness}, from which we use the simulator interfaces. The planner, perception, harness and agent described here are new.

\paragraph{Implementation on \lp (one arm).}
\label{sec:method-two}
The harness and the VLA both send end-effector delta actions.
Ten atom kinds are owned by the harness and eight are tried by the VLA first. The VLA starts each of its atoms exactly where the preceding harness atom ended.
Fixtures (cabinet, stove, microwave) get a part model from perception, so goals can refer to a drawer or a knob.
The planner also labels each instance with one of 28 object classes.
The vocabulary has seven predicates, and the planner is called once per episode.
When a goal cannot be served, the harness may put a short query with a fixed set of answer types to the planner before the goal fails.

\paragraph{Implementation on \rt (two arms).}
The vocabulary has six predicates.
All atoms are scripted, with joint-space motions planned by cuRobo~\citep{sundaralingam2023curobo} for the nearer arm that can complete the whole chain.
The VLA runs whole tasks rather than single atoms, because a \pio checkpoint for \rt did not follow atom-level instructions in our tests (\S\ref{sec:analysis}).
It takes over when the harness declines a task that it cannot script or plan, and it can also be called after the harness has failed.
To let the VLA start from an untouched scene, the planner is called twice.
The first call follows a scan with the fixed camera only, during which no arm moves, and the harness then accepts or declines the task.
If it accepts, the scene is scanned again with all cameras and the planner is called on the new instances.

\begin{table}[!ht]
\centering
\newcommand{\dl}[1]{{\footnotesize\textcolor{black!55}{#1}}}
\small
\setlength{\tabcolsep}{2.9pt}
\begin{tabular}{l c@{}l@{}}
\toprule
\textbf{Method} & \textbf{SR (\%)} \\
\midrule
$\pi_0$~\citep{chen2026robotwin}                 & 16.3 \\
StarVLA~\citep{yuan2026qwenrobotmanip}           & 10.6 \\
GR00T N1.7~\citep{yuan2026qwenrobotmanip}        & 20.7 \\
\pio~\citep{yuan2026qwenrobotmanip}              & 47.9 \\
Qwen-RobotManip~\citep{yuan2026qwenrobotmanip}   & \textbf{62.6} \\
LingBot-VLA~\citep{zhang2026harness}             & 50.4 \\
\midrule
\hvla, Codex~\citep{zhang2026harness}            & 58.0 \\
\hvla, Claude Code~\citep{zhang2026harness}      & 58.4 \\
\midrule
\hlbegin\rule[-4.2pt]{0pt}{13.8pt}\sys                           & \textbf{62.6} & \hlend \\
\bottomrule
\end{tabular}
\caption{Results on \rt (domain-randomized; SR = success rate in \%). \sys uses a frozen \pio checkpoint trained on clean scenes only. Each row above ours cites the paper that reports its number.}
\label{tab:main-rt}
\vspace{-0.2in}
\end{table}

\begin{table*}[t]
\centering
\small
\setlength{\tabcolsep}{4pt}
\begin{tabular}{llccccc@{}l@{}}
\toprule
 & & & & \multicolumn{3}{c}{\textbf{LLM use per episode}} \\
\cmidrule(lr){5-7}
\textbf{System} & \textbf{LLM} & \textbf{Memory} & \textbf{Succ.\ (\%)} & \textbf{Calls} & \textbf{Input} & \textbf{Output} \\
\midrule
\multicolumn{7}{l}{\emph{\lp, task and position perturbations (80 tasks)}} \\
\hvla~\citep{zhang2026harness} & GPT-6 Astra & yes & 92.6 & n.r. & n.r. & n.r. \\
\hvla, re-run~\citep{xu2026chunkact} & GPT-5.6-sol & yes & 78.8 & 24.2 & 2.2M & 8.5k \\
ChunkAct~\citep{xu2026chunkact} & GPT-5.6-sol & offline & 83.8 & 8.3 & 0.5M & 3.7k \\
ORA, no VLA~\citep{yang2026ora} & DeepSeek-V4.1-Flash & no & 81.4 & 27$^\dagger$ & 3.1M$^\dagger$ & $\sim$100k \\
\hlbeginslim\rule[-3.5pt]{0pt}{11.9pt}\sys & GPT-6 Astra & no & 92.0 & 3.4 & 27.1k & 0.5k & \hlend \\
\quad{\footnotesize\textcolor{black!55}{reduction vs.\ \hvla}} & & & & {\footnotesize\textcolor{black!55}{7.1$\times$}} & {\footnotesize\textcolor{black!55}{81$\times$}} & {\footnotesize\textcolor{black!55}{17$\times$}} \\
\midrule
\multicolumn{7}{l}{\emph{\lp, Long tasks under position perturbation only (10 tasks), same LLM}} \\
\hvla, our re-run & GPT-6 Astra & yes & & 29.8 & 2.7M & 5.8k \\
\hlbeginslim\rule[-3.5pt]{0pt}{11.9pt}\sys & GPT-6 Astra & no & & 9.2 & 76k & 0.8k & \hlend \\
\quad{\footnotesize\textcolor{black!55}{reduction vs.\ \hvla}} & & & & {\footnotesize\textcolor{black!55}{3.2$\times$}} & {\footnotesize\textcolor{black!55}{36$\times$}} & {\footnotesize\textcolor{black!55}{6.9$\times$}} \\
\midrule
\multicolumn{7}{l}{\emph{\rt, domain-randomized (50 tasks)}} \\
\hvla~\citep{zhang2026harness} & Claude Code & yes & 58.4 & n.r. & n.r. & n.r. \\
ORA, no VLA~\citep{yang2026ora} & DeepSeek-V4.1-Flash & no & 69.2 & 28$^\dagger$ & 3.7M$^\dagger$ & $\sim$100k \\
\hlbeginslim\rule[-3.5pt]{0pt}{11.9pt}\sys & GPT-6 Astra & no & 62.6 & 2.1 & 7.8k & 0.2k & \hlend \\
\quad{\footnotesize\textcolor{black!55}{reduction vs.\ ORA}} & & & & {\footnotesize\textcolor{black!55}{13$\times$}} & {\footnotesize\textcolor{black!55}{470$\times$}} & {\footnotesize\textcolor{black!55}{$\sim$500$\times$}} \\
\bottomrule
\end{tabular}
\caption{Success and LLM cost (calls, input and output tokens) against other robot-use agents on the same benchmark formats. Numbers of other systems are as reported by the cited source, except our re-run; n.r.\ = not reported; memory ``offline'' = task memory compiled into chunks before testing; $^\dagger$ = median. The \hvla VLAs are the same \pio checkpoint as ours on \lp and a VLA post-trained by its authors on \rt.}
\label{tab:cost}
\vspace{-0.2in}
\end{table*}

\paragraph{Configurations.}
\emph{VLA alone} runs the checkpoint on the task instruction with the benchmark's step limit.
\sys is the \emph{full} system.
\emph{No agent} disables agent takeovers.
\emph{No VLA} additionally removes the VLA, so only the harness acts.
All configurations of one benchmark run the same episodes.
On \lp the harness configurations run under a larger step budget than the VLA alone, as an agentic harness needs (Appendix~\ref{sec:app-protocol}). On \rt every configuration runs under the benchmark's step limit, which includes the scan and the scripted atoms.
Success is the benchmark's own signal; it ends the episode and is never shown to the planner, the harness or the agent.

\section{Results}
\label{sec:results}

\paragraph{\sys improves the frozen VLA on both benchmarks.}
Tables~\ref{tab:main} and~\ref{tab:main-rt} give the results.
\sys raises the success rate of the same frozen VLA from 44.0\% to 92.0\% on \lp and from 46.8\% to 62.6\% on \rt, and the gain holds in every cell of \lp (Table~\ref{tab:ablation}).
Compared with prior systems, \sys is level with \hvla~\citep{zhang2026harness} on \lp (92.6\%) without a task memory.
On \rt it is above \hvla (58.4\%), although our VLA was never trained on randomized scenes.

\paragraph{LLM cost.}
Table~\ref{tab:cost} compares the LLM use per episode with other RUAs.
\sys makes 3.4 LLM calls and reads 27.1k input tokens per \lp episode, and 2.1 calls and 7.8k tokens per \rt episode.
The other systems with a reported cost need 8 to 30 calls and 0.5M to 3.7M input tokens~\citep{xu2026chunkact,yang2026ora}.
Against \hvla, \sys uses about one seventh of the calls and 80 times fewer input tokens.
We also compare both systems with the same LLM on the most representative task category, the long-horizon tasks.
There, our re-run of \hvla makes 29.8 calls and reads 2.7M input tokens per episode, against 9.2 calls and 76k tokens for \sys.
The cost is low because the planner is called only at the start of an episode and the agent only after a failed atom.
\sys thus reaches its success rates at a small fraction of the LLM cost of prior RUAs.

\begin{table*}[t]
\centering
\small
\newcommand{\dl}[1]{{\footnotesize\textcolor{black!55}{#1}}}
\setlength{\tabcolsep}{4pt}
\begin{tabular}{l ccccccccc c@{}l@{}}
\toprule
 & \multicolumn{9}{c}{\textbf{\lp}} & \textbf{\rt} \\
\cmidrule(lr){2-10}\cmidrule(l){11-11}
\textbf{Configuration} & Spat-T & Spat-S & Obj-T & Obj-S & Goal-T & Goal-S & L10-T & L10-S & Overall & Overall \\
\midrule
VLA alone                      & 41.0 & 56.0 & 57.0 & 71.0 & 35.0 & 36.0 & 47.0 & 9.0 & 44.0 & 46.8 \\
Ours, no VLA                   & 94.0 & 89.0 & \textbf{100.0} & \textbf{100.0} & 79.0 & 70.0 & 64.0 & 69.0 & 83.1 & 33.4 \\
Ours, no agent                 & 92.0 & 92.0 & 98.0 & 99.0 & 96.0 & 78.0 & 61.0 & 73.0 & 86.1 & 62.0 \\
\hlbeginslim\rule[-3.5pt]{0pt}{11.9pt}\sys (full)                    & \textbf{97.0} & \textbf{98.0} & \textbf{100.0} & 99.0 & \textbf{99.0} & \textbf{86.0} & \textbf{79.0} & \textbf{78.0} & \textbf{92.0} & \textbf{62.6} & \hlend \\
\quad\dl{$\Delta$ vs.\ VLA alone} & \dl{+56.0} & \dl{+42.0} & \dl{+43.0} & \dl{+28.0} & \dl{+64.0} & \dl{+50.0} & \dl{+32.0} & \dl{+69.0} & \dl{+48.0} & \dl{+15.8} \\
\bottomrule
\end{tabular}
\caption{Component ablation (success rate in \%). All configurations of one benchmark run the same episodes with the same frozen \pio checkpoint. Bold marks the best value per column.}
\label{tab:ablation}
\vspace{-0.2in}
\end{table*}

\paragraph{Time.}
We also compare the time per episode.
A full \sys episode on \lp takes 82\,s on average on one GPU (median 57\,s), of which the LLM takes 22.3\,s.
The VLA alone takes 15\,s (median), as it spends no time on the scan and the scripted atoms.
For \hvla, \citet{zhang2026harness} report mean planner durations of 344\,s and 529\,s per \lp episode, without and with high reasoning effort.
In our re-run its planner session lasts 523\,s on average, of which only 49\,s is tool execution.
A whole \sys episode is thus at least four times shorter than the planner time of \hvla.
The time is short for the same reason as the LLM cost: few LLM calls are made.
\sys thus also needs a small fraction of the time of \hvla.

\section{Ablation Study}
\label{sec:analysis}

\paragraph{Component ablation.}
We remove the components step by step (Table~\ref{tab:ablation}).
Without the agent, \sys loses 5.9 points on \lp and 0.6 on \rt.
Without the VLA as well, it loses a further 3.0 and 28.6 points.
With the VLA alone, it is 48.0 and 15.8 points below the full system.
The benchmarks differ because the VLA has a different role in each (\S\ref{sec:method-two}).
The \lp checkpoint follows atom-level prompts, so the VLA runs single contact atoms, most of which also have a scripted version.
On \rt, a \pio checkpoint did not follow atom-level instructions in our tests, so the VLA runs whole tasks, namely those that the harness declines.
Removing the VLA therefore costs little on \lp and much on \rt.
All three components thus contribute, and the full system is the best configuration on both benchmarks.

\begin{table}[h]
\centering
\small
\setlength{\tabcolsep}{2.5pt}
\begin{tabular}{lc@{}l@{}}
\toprule
\textbf{Configuration} & \textbf{\lp} \\
\midrule
\hlbeginslim\rule[-3.5pt]{0pt}{11.9pt}\sys (full) & 94.4 & \hlend \\
\quad VLA on pull atoms only & 91.9 \\
\quad without atom-end checks & 88.8 \\
\bottomrule
\end{tabular}
\caption{Variants of the handover on \lp (success in \%), run on fewer seeds.}
\label{tab:ablation-handover}
\vspace{-0.2in}
\end{table}

\paragraph{Handover variants.}
Table~\ref{tab:ablation-handover} varies two parts of the handover between the harness and the VLA (\S\ref{sec:method-handover}).
These are which atoms the VLA runs, and whether an atom is checked at its end.
When the VLA runs only the pull atom instead of all contact atoms, the success rate drops from 94.4\% to 91.9\%.
When the checks at atom ends are switched off, it drops to 88.8\%, with 17\% more environment steps.
The first change costs success because a contact atom then has one executor instead of two.
In the full system the VLA tries first and the scripted atom is the fallback.
The second costs more because 17.9\% of the atom checks fail.
Without the checks, a failed VLA atom is never retried or replaced by a scripted one.
Both parts of the handover thus contribute to the full system.

\begin{figure*}[t]
\centering
\includegraphics[width=\textwidth]{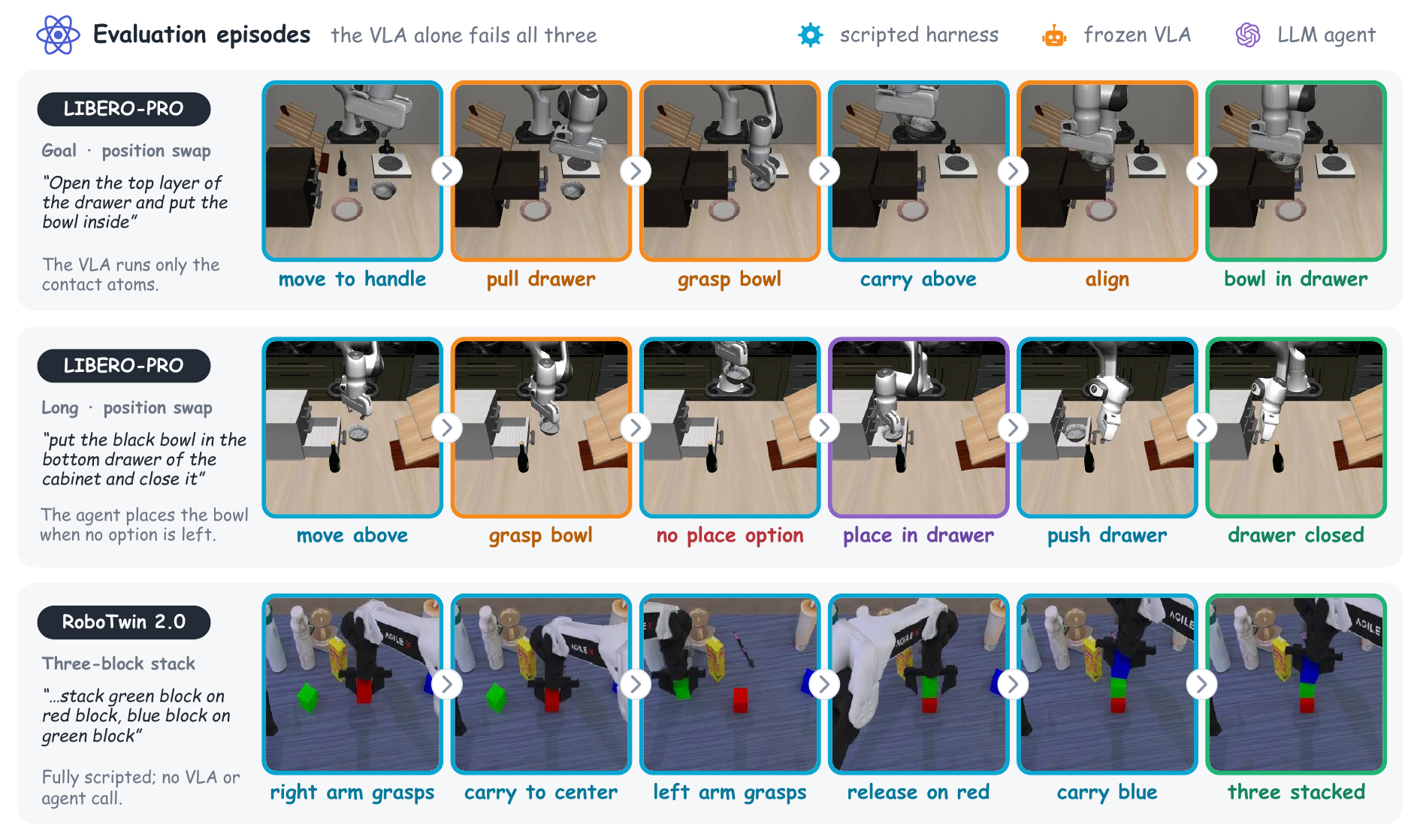}
\caption{Episodes that the VLA alone fails and \sys solves. The border color of a frame shows who executes the atom: the scripted harness, the frozen VLA, or the LLM agent; green marks the verified goal. Top: the harness moves to the handle, the VLA pulls the drawer and grasps, the harness transports. Middle: the harness moves above the bowl and the VLA grasps it. No option is left for placing it in the drawer, so the LLM agent places it, and the harness pushes the drawer closed. Bottom: on \rt the whole chain is scripted, with no VLA or agent call.}
\label{fig:qual}
\vspace{-0.2in}
\end{figure*}
\begin{table}[t]
\centering
\small
\setlength{\tabcolsep}{4pt}
\begin{tabular}{lcc}
\toprule
\textbf{Atom kind} & \textbf{VLA} & \textbf{Scripted} \\
\midrule
align to object   & 372/439 \;(84.7) & 234/250 \;(93.6) \\
align onto target & 195/276 \;(70.7) & 113/137 \;(82.5) \\
grasp             & 309/362 \;(85.4) & 180/180 \;(100) \\
pull (drawer)     & 8/18 \;(44.4)    & 0/28 \;(0) \\
\bottomrule
\end{tabular}
\caption{First attempts of an atom that pass their own effect check (\%), on a separate set of \lp episodes. VLA: runs of the full system; scripted: the no-VLA configuration. Kinds whose check does not measure the effect (push, turn) are omitted.}
\label{tab:atoms}
\vspace{-0.2in}
\end{table}

\paragraph{Atom-level comparison.}
Table~\ref{tab:atoms} compares the two executors, the VLA and the scripted atom, on the contact atoms of \lp that both can run.
For aligning and grasping, the scripted atom passes its check more often: 82.5\% to 100\%, against 70.7\% to 85.4\% for the VLA.
For pulling a drawer, the VLA passes in 44.4\% of first attempts and the scripted atom never does.
At the episode level, the no-agent configuration solves 85\% of the drawer-opening tasks with the VLA and none without it.
The two executors thus differ by the kind of contact.
The scripted atom is more reliable on rigid objects, and only the VLA handles the articulated one.
\sys therefore keeps both, with the VLA first and the scripted atom as the fallback.
This order costs little where the scripted atom is stronger, because a failed VLA atom is replaced by the scripted one.
It also covers the pull, where no scripted atom succeeds.
Table~\ref{tab:ablation-handover} confirms the choice: giving the VLA only the pull lowers the success rate from 94.4\% to 91.9\%.
Using both executors on every contact atom is thus better than assigning each atom to one of them.

\begin{table}[t]
\centering
\small
\setlength{\tabcolsep}{4pt}
\begin{tabular}{@{}lcc@{}}
\toprule
\textbf{Prompt of the VLA atom} & \textbf{Actions per call} & \textbf{Grasp} \\
\midrule
atom template           & 5  & 57.7 \\
atom template           & 10 & 61.5 \\
full task sentence      & 5  & 65.4 \\
full task sentence      & 10 & 61.5 \\
atom template with arm  & 5  & 53.8 \\
\midrule
\textbf{Start state of the VLA} & & \textbf{Task} \\
\midrule
reset state               & & 70.0 \\
state left by the harness & & 33.3 \\
\bottomrule
\end{tabular}
\caption{Handover tests on \rt with a different public \pio checkpoint (success in \%; 26 atoms per row at the top, 30 episodes at the bottom).}
\label{tab:handover-tests}
\vspace{-0.2in}
\end{table}

\paragraph{Harness-to-VLA handover.}
On \rt the VLA runs whole tasks, not single atoms as on \lp.
This design follows from two tests made during development with a different public \pio checkpoint for \rt (Table~\ref{tab:handover-tests}).
First, the VLA did not follow atom-level prompts.
It completed 57.7\% of the grasp atoms with an atom prompt and 65.4\% with the full task sentence, and the five prompt conditions were not distinguishable.
Second, it continued worse from a state left by the harness than from the reset state, solving 33.3\% against 70.0\% of the episodes.
The official checkpoint shows the same effect in our evaluation.
In the scenes where the harness acted before the VLA continued, the no-agent configuration solves 29.7\% and the VLA alone 41.6\%.
The \rt flow therefore hands over only whole tasks, preferably before the arm has moved.

\paragraph{Qualitative analysis.}
Figure~\ref{fig:qual} shows three episodes that the VLA alone fails and \sys solves, one for each mechanism studied in this section.
The first shows the division of labor of Table~\ref{tab:atoms}.
The harness does the positioning and the transport, and the VLA does the contact atoms.
These include the pull that the scripted atom never achieves.
The second shows the recovery by the agent (Table~\ref{tab:ablation}).
No option is left for placing the bowl in the drawer, so the agent places it, and the harness then closes the drawer.
The third shows the \rt flow.
When the goal is expressible in the harness predicates, the whole chain runs without a VLA step.
In all three, every atom goes to an executor that can complete it.
A failure is caught at the atom where it occurs, which is why \sys solves these episodes.

\section{Conclusion}
\label{sec:conclusion}

In this paper, we examine whether robot-use agents (RUAs) need to call an LLM at every step and find that they do not.
Once a task is split into atomic actions, executing an atom requires precise control rather than reasoning.
The LLM is then needed only to plan the task and to recover from failures.
\sys follows this division.
A planner states the goals, analytic primitives and a frozen VLA execute the atoms according to their strengths, and an LLM agent acts only after a failure.
Without task memory or fine-tuning, \sys raises the success rate of a frozen \pio from 44.0\% to 92.0\% on \lp and from 46.8\% to 62.6\% on \rt.
On \lp, it matches \hvla with one seventh of the LLM calls and about 80 times fewer input tokens, and the ablation study confirms that each component contributes.
These results show that the robustness of RUAs does not depend on per-step LLM calls.
We hope that atom-level decomposition can serve as a basis for RUAs that are both robust and efficient.

\section*{Limitations}
\sys hands single atoms to a VLA that was trained on whole tasks, and current VLAs do not yet handle atoms well.
On \lp the VLA often fails the check of its atom and has to be retried or replaced by a scripted atom.
On \rt a \pio checkpoint did not follow atom-level prompts in our tests, so the VLA runs whole tasks only.
Handling every atom reliably requires a VLA trained on atom-level actions, which we leave to future work.

\bibliography{refs}

\clearpage 
\appendix
\section{Protocol Details}
\label{sec:app-protocol}
\paragraph{Evaluation episodes.}
We evaluate on ten episodes of every \lp task (800 episodes) and on ten scenes per \rt task (500 scenes).
All runs use the same frozen code, prompts and thresholds.
Episodes with a provider error in their LLM log were discarded whatever their outcome and re-run.
The variants in Table~\ref{tab:ablation-handover} were run once on two episodes per task (160 episodes).
\paragraph{Step limits.}
On \lp the VLA-alone configuration runs for at most 220 (Spatial), 280 (Object), 300 (Goal) or 520 (Long) policy steps.
The harness configurations run under a budget of 9{,}000 environment steps and 1{,}500\,s of wall time per episode, with at most eight planner calls.
On \rt every configuration runs under the official per-task step limit (400--1{,}700 steps), and the scan and scripted motions count against it.
\paragraph{Simulator signals.}
The harness reads RGB-D images, camera models, joint and gripper state, the task sentence, and the fact that an episode has ended.
On \lp, object and joint states of the simulator are requested during evaluation runs by a logger for offline analysis; no decision reads them.
On \rt the ground-truth interface is switched off.

\paragraph{Compute.}
Each run uses one GPU, 6 CPU cores and 32\,GB of memory, with six (\lp) or four (\rt) episodes in parallel.

\section{Paired Comparisons}
\label{sec:app-stats}

\begin{table}[h]
\centering
\footnotesize
\setlength{\tabcolsep}{6pt}
\begin{tabular}{@{}lc@{}}
\toprule
\textbf{Comparison} & $b{:}c$ \\
\midrule
\multicolumn{2}{@{}l}{\emph{\lp, 800 episodes}} \\
\sys vs.\ VLA alone & 395\,:\,11 \\
\sys vs.\ no agent & 65\,:\,18 \\
\sys vs.\ no VLA & 87\,:\,16 \\
no agent vs.\ no VLA & 64\,:\,40 \\
\midrule
\multicolumn{2}{@{}l}{\emph{\rt, 500 scenes}} \\
\sys vs.\ VLA alone & 106\,:\,27 \\
\sys vs.\ no agent & 22\,:\,19 \\
no agent vs.\ VLA alone (101 scenes) & 10\,:\,22 \\
\midrule
\multicolumn{2}{@{}l}{\emph{Handover variants, 160 episodes}} \\
no atom-end checks vs.\ \sys & 1\,:\,10 \\
VLA on pull only vs.\ \sys & 2\,:\,6 \\
\bottomrule
\end{tabular}
\caption{Paired comparisons: episodes solved by only one of the two configurations.}
\label{tab:stats}
\end{table}

Table~\ref{tab:stats} compares configurations on the same episodes: $b{:}c$ counts the episodes that only the first or only the second configuration solves.
\sys solves far more episodes than it loses against the VLA alone on both benchmarks, and against the no-agent and no-VLA configurations on \lp.
On \rt the agent changes few scenes.
Both handover variants lose more episodes than they gain.

\section{Breakdowns}
\label{sec:app-breakdown}
Table~\ref{tab:rt-routes} gives the \rt results by what the harness did in the no-agent configuration.
The gain over the VLA alone comes from the scenes that the scripted chain finishes.
Where the VLA continues after the harness has acted, it solves fewer scenes than alone (\S\ref{sec:analysis}).

In the no-agent configuration the harness declined 232 \rt scenes, most of them for a goal type without scripted atoms (107) or a goal outside the predicates (67).

\begin{table}[h]
\centering
\small
\setlength{\tabcolsep}{3pt}
\begin{tabular}{lcccc}
\toprule
\textbf{Harness outcome} & $n$ & VLA & no agent & full \\
\midrule
ended in chain& 167 & 84 & 167 & 163 \\
declined $\rightarrow$ VLA& 232 & 108 & 113 & 113 \\
chain failed $\rightarrow$ VLA& 52 & 18 & 15 & 16 \\
verified $\rightarrow$ VLA& 19 & 10 & 6 & 8 \\
unverified $\rightarrow$ VLA& 30 & 14 & 9 & 13 \\
\midrule
Total                           & 500 & 234 & 310 & 313 \\
\bottomrule
\end{tabular}
\caption{\rt successes by the outcome of the scripted chain in the no-agent configuration: the episode ended inside the chain; the harness declined and the VLA ran from the start; the chain failed, or finished with its goals verified or unverified, and the VLA continued.}
\label{tab:rt-routes}
\end{table}

\section{Predicate Vocabulary}
\label{sec:app-vocab}
\paragraph{\lp.} \texttt{On(obj, target)}, \texttt{In(obj, target)}, \texttt{OnRegion(obj, \{rel, ref\})}, \texttt{Open(target)}, \texttt{Close(target)}, \texttt{TurnOn(target)}, \texttt{TurnOff(target)}.
Objects are instance IDs; a target is an instance ID, optionally with a part of a fixture (a drawer level, a burner, an interior).
\paragraph{\rt.} \texttt{on}, \texttt{beside}, \texttt{at}, \texttt{held}, \texttt{opened}, \texttt{pressed}, plus the marker \texttt{unexpressed} for goals outside the vocabulary.
In the final configuration the harness executes \texttt{on}, \texttt{beside}, some \texttt{at} regions and a single-hand \texttt{pressed}; other goals are routed to the VLA.

\begin{table*}[t]
\centering
\small
\setlength{\tabcolsep}{4pt}
\begin{tabular}{lll}
\toprule
\textbf{Atom kind} & \textbf{Owner} & \textbf{Check at the end of the atom} \\
\midrule
move above / in front / behind / beside & harness & end-effector inside the tolerance box around the target \\
move out (of a cavity) & harness & gripper no longer inside the measured cavity \\
carry above & harness & tolerance box, and the object is still held (finger width) \\
descend to / onto & harness & within tolerance of the target, or contact; still holding (onto) \\
lift & harness & still holding, and risen at least 3\,cm \\
release & harness & fingers opened beyond the hold width \\
\midrule
align to / onto & VLA, then harness & within tolerance of the target; still holding (onto) \\
grasp & VLA, then harness & finger width matches an object of the expected class \\
grasp part / release part (knob) & VLA, then harness & closed on something / opened beyond the hold width \\
pull, push, turn & VLA & goal predicate verified by perception \\
\bottomrule
\end{tabular}
\caption{Atom kinds on \lp. ``VLA, then harness'': the VLA tries first, is retried once, and is then replaced by the scripted atom. Tolerance boxes come from offline statistics of the benchmark's training demonstrations.}
\label{tab:lp-atoms}
\end{table*}

\section{Atoms and Checks}
\label{sec:app-atoms}
Table~\ref{tab:lp-atoms} lists the atom kinds of the \lp implementation with their owners and checks.
On \rt a transport goal runs as one scripted chain, from re-measuring the object to verifying the goal.
Each stage is checked when it ends, and the first failed check stops the chain.

\section{Agent}
\label{sec:app-agent}
\paragraph{\lp.}
The agent is called when every option for a goal is exhausted, or when an object is lost and the planner gives up on it.
It has 13 tools and no budget of its own; it is bounded by the episode's budgets.
On the evaluation episodes it took over 141 times in 83 episodes, of which the system solves 31; the no-agent configuration solves 25 of the same 83.
\paragraph{\rt.}
The agent is called when a scripted stage fails with a measurable object, or when the feasibility check refuses a goal.
It has 11 tools. A takeover is limited to 12 turns and 232 environment steps, with one takeover per goal and at most four VLA calls.
On the evaluation scenes it took over in 42 scenes, of which 14 are solved.
\paragraph{Cost.}
Table~\ref{tab:llm-split} splits the LLM usage between the planner and the agent.

\begin{table}[h]
\centering
\small
\setlength{\tabcolsep}{4pt}
\begin{tabular}{@{}llccc@{}}
\toprule
 & & calls & input & output \\
\midrule
\lp & planner & 936 & 6.46M & 240.8k \\
(800) & agent & 1752 & 15.25M & 121.4k \\
\midrule
\rt & planner & 802 & 3.01M & 82.9k \\
(500) & agent & 260 & 0.87M & 14.5k \\
\bottomrule
\end{tabular}
\caption{Total LLM calls and tokens of \sys over the evaluation episodes.}
\label{tab:llm-split}
\end{table}

\end{document}